\documentclass{article}
\usepackage{microtype}
\usepackage{graphicx}
\usepackage{subfigure}
\usepackage{booktabs}
\usepackage{amsmath}

\usepackage[hyphens]{url}
\usepackage{hyperref}
\AtBeginDocument{\hypersetup{pdfsubject={HAMP}}}
\usepackage[preprint]{mlsys2025}

\mlsystitlerunning{HAMP: Hessian Aware Automatic Mixed Precision QAT for Resource Constrained AI Systems}

\begin{document}

\twocolumn[
\mlsystitle{HAMP: Hessian Aware Automatic Mixed Precision QAT for Resource Constrained AI Systems}
\mlsyssetsymbol{equal}{*}

\begin{mlsysauthorlist}
\mlsysauthor{Abhijeet Manoj Pal}{ti}
\mlsysauthor{Adithya Thonse}{ti}
\mlsysauthor{Manu Mathew}{ti}
\end{mlsysauthorlist}

\mlsysaffiliation{ti}{Texas Instruments, Bengaluru, India Emails: \texttt{\{thonse, manu.mathew\}@ti.com}}

\mlsyscorrespondingauthor{Abhijeet Pal}{a-pal@ti.com, abhijeet12pal@gmail.com (Preferred)}

\mlsyskeywords{QAT, MCUs, Automatic Quantization, Hessian-Aware, Edge AI, TinyML}

\vskip 0.3in

\begin{abstract}
Resource constrained AI Systems require aggressive model compression while preserving accuracy. Existing quantization methods are ill suited for this setting. Post Training Quantization (PTQ) fails on small, domain-specific datasets which are prevalent in microcontroller (MCUs) applications. Uniform Quantization Aware Training (QAT) assigns identical bitwidths to all layers regardless of sensitivity. This causes catastrophic accuracy loss on regression tasks and models are not compressed as they could have been. We present HAMP, a fully automatic, deterministic, Hessian aware mixed precision QAT pipeline that assigns hardware constrained bitwidths per layer. It uses a greedy algorithm and automatically selects the target average bitwidth using a binary search over calibration runs. On a regression task, HAMP recovers model performance where uniform 8-bit QAT fails completely (R$^2$: -172 to 0.99). It also achieves 1.03x-1.73x faster inference over uniform 8-bit QAT and 1.3x-5.5x SRAM reduction over float32 baselines for classification datasets. It is validated across 23 datasets spanning classification, regression, anomaly detection and forecasting on commercially available MCU devices. It is also benchmarked at MLPerf Tiny benchmark datasets.

\end{abstract}
]

\printAffiliationsAndNotice{} 

\section{Introduction}
\label{introduction}

Resource constrained edge AI systems enable real time inference eliminating the need for cloud connectivity. These systems have constrained RAM and Flash. Such constraints limit the models that can be deployed for inference. Convolutional Neural Networks (CNNs) are generally used in Edge AI devices as they provide a balance between accuracy, inference time, RAM and Flash usage. Such small models are trained on small datasets that are usually collected by the same device. The amount of data that can be collected is often limited. Quantization reduces model size by converting floating-point weights and activations to lower-bit integer representations \cite{survey}. However, Post Training Quantization (PTQ) shows a severe drop in accuracy for small datasets as it is not able to adapt weights to compensate for quantization error. It relies on a calibration set for range estimation which is unreliable when data is scarce. Quantization-Aware Training (QAT) addresses this by simulating quantization errors during the training process. However, existing QAT methods for microcontrollers (MCUs) exclusively rely on uniform bit assignment, i.e., all layers are assigned the same bitwidth. This prevents further weight and activation compression while maintaining accuracy benchmarks. MCU based inference runs on fixed-point Neural Processing Units (NPUs). These NPUs are hardware accelerators that support only integer 2, 4 and 8 bit precision. This makes float32 bit layers incompatible with NPU execution. 

Mixed precision quantization assigns different bitwidths to individual layers on the basis of sensitivity. HAWQ \cite{hawq} and HAWQ-V2 \cite{hawqv2}
established Hessian based sensitivity estimation for mixed precision quantization. However, both methods operate under PTQ, which is not appropriate for MCUs. Also, the Pareto-frontier based bit assignment approach of HAWQ-V2 \cite{hawqv2} is computationally intensive and a simpler algorithm suffices for small datasets and models. HAWQ \cite{hawq} and HAWQ-V2 \cite{hawqv2} are evaluated only for classification datasets, whereas real world applications also involve regression, forecasting and anomaly detection. HAWQ \cite{hawq} and HAWQ-V2 \cite{hawqv2} also assume unrestricted bitwidth choices since they target GPUs and MPUs, whereas Neural Processing Units on Microcontrollers support only a fixed set of bitwidths. Uniform QAT catastrophically fails on regression models as the initial and final layers are much more sensitive compared to the other layers. We observe uniform 8-bit QAT reduces R$^{2}$ score from 0.99 to -172 on the load-estimation task, rendering the model unusable.

We present HAMP, a fully automatic, deterministic, Hessian aware mixed precision QAT pipeline constrained to hardware supported bitwidths. Our method computes per-layer sensitivity via the largest eigenvalue of the Hessian using the power-iteration method as in HAWQ \cite{hawq}. We use a greedy algorithm that assigns hardware specific bitwidths to maximize metric recovery per unit bitwidth cost. The target average bitwidth is calibrated using a binary search over calibration runs. It also applies a recursive correction to prevent over promotion of low sensitivity layers. The pipeline requires no user intervention and generalizes across classification, regression, anomaly detection and forecasting. We benchmark results against uniform QAT for RAM, Flash and inference time for a large set of datasets. The results are also compared for MLPerf benchmarks. HAMP recovers from catastrophic uniform QAT failures and generally achieves better compression and lower inference time than uniform QAT across evaluated tasks. Our contributions can be summarized as follows:
\begin{enumerate}
    \item The first Hessian aware mixed precision QAT pipeline for MCU deployment. Integrates per layer sensitivity estimation, hardware-constrained bit assignment, automatic calibration into a fully deterministic, end to end automatic pipeline
    \item A greedy bitwidth assignment algorithm constrained to hardware supported bitwidths, using a quantization noise weighted efficiency metric that is computationally efficient and deterministic
    \item Automatic average bitwidth calibration using binary search over calibration runs with task specific accuracy thresholds, eliminating the need for manual bitwidth assignment
    \item A sensitivity guided NPU compatibility correction that offloads incompatible layers to a compatible bitwidth, minimizing CPU offloading while preserving accuracy
\end{enumerate}
The remainder of the paper is organized as follows: In Section 2, we discuss the related and previous work done on the topic and why they are not suitable for resource constrained edge AI systems. In Section 3, we define our complete methodology. In Section 4 we present experimental results across classification, regression, anomaly detection and forecasting tasks. We also benchmark on MLPerf Tiny and present ablation studies in the same section.

\section{Related Work}

\subsection{Hessian Aware Mixed Precision Quantization}
HAWQ \cite{hawq} introduces Hessian as a sensitivity measure for mixed precision quantization. It uses the largest eigenvalue of the Hessian of the loss with respect to the layer weights as a proxy for quantization sensitivity. The sensitivity is calculated using the power iteration method. Layers with larger eigenvalues are more sensitive and are assigned higher bitwidths. HAWQ divides the model into blocks and calculates the sensitivity block-wise. It then divides the sensitivity estimates across the constituent layers within the block. We find that layer-wise estimation is better suited for compact architectures than block-wise estimations. Additionally, HAWQ operates on the Post Training Quantization (PTQ) method, which we observe leads to significant accuracy degradation on small datasets which are prevalent in constrained AI systems. The bitwidth assignment following sensitivity computation is manual. The sensitivity is recomputed recursively after each layer assignment. This adds an overhead which our single pass approach eliminates.

HAWQ-V2 \cite{hawqv2} improves upon HAWQ \cite{hawq} by illustrating that the trace of the Hessian eigenvalue matrix is a better sensitivity metric than the largest eigenvalue. It introduces a Pareto frontier based automatic bit assignment and also extends mixed-precision quantization for activations. However, HAWQ-V2 retains the PTQ framework which fails to preserve accuracy in low data regimes. The Pareto frontier approach requires evaluating the model conversions multiple times. This is computationally expensive relative to our binary search based calibration strategy. For the MCUs which we have tested, their Neural Processing Units (NPUs) enforce a uniform activation bitwidth. This renders mixed-precision activation quantization inapplicable in our setting. For the compact convolutional and linear layers of small models, we find that the largest eigenvalue is a sufficient sensitivity estimate and a one time sensitivity calculation is adequate for bit assignment. The bitwidth search space for HAWQ-V2 \cite{hawqv2} and HAWQ \cite{hawq} is not constrained, whereas NPUs constrain the bitwidths they can support. HAWQ-V3 \cite{hawqv3} extends the HAWQ framework to dyadic quantization, constraining bitwidths to integer hardware compatible values. However, it targets GPU and MPU deployment. It does not address the fixed bitwidth set of an NPU e.g. $\{2,4,8\}$. Our method is hardware-aware and follows these constraints.

\subsection{Hardware Aware Bit Assignment}
HAQ \cite{haq} frames the bitwidth selection as a reinforcement learning (RL) problem. It uses hardware latency as a reward signal to guide learning. This enables hardware aware, fully automatic bit assignment. However, RL based search is non-deterministic. It also requires a large number of evaluation steps, i.e., it is computationally intensive. HAQ is designed for GPU inference hardware and the bitwidth search space is not fixed. We constrain the bitwidths to the space which is NPU supported. Also, our method is less computationally intensive and deterministic.

\subsection{Quantization Aware Training}
Quantization Aware Training (QAT) simulates the quantization effects during the forward pass. The straight through estimator \cite{bengio} is used to propagate the gradients through the non-differentiable quantization operations in the backward pass. The QAT framework for integer only hardware inference \cite{jacob} forms the basis of most deployed quantized models. Methods such as PACT \cite{pact} and LSQ \cite{lsq} refine the clipping parameters and learn per layer step sizes respectively. However, existing QAT methods apply uniform quantization across all layers. We combine QAT with Hessian aware layer wise sensitivity to enable mixed precision QAT. This recovers accuracy on tasks such as regression where uniform QAT fails drastically.

\subsection{MCU Deployment and Edge AI}
The MLPerf Tiny benchmark \cite{mlperf} establishes a standardized evaluation of machine learning inference on microcontrollers. It covers classification, keyword spotting, visual wake words and anomaly detection. MCUNet \cite{mcu_net} demonstrates efficient Deep Neural Network inference on IoT Devices. However, it does not address mixed precision quantization under fixed NPU bitwidth constraints. Prior mixed precision methods do not target the NPU hardware constraints. They also focus exclusively on classification tasks. Regression, forecasting and anomaly detection remain largely unaddressed. Our method targets MCU NPU constraints and is validated across all four task types on commercially available MCU hardware.

\section{Methodology}
\begin{figure*}[t]
  \centering
  \includegraphics[width=\textwidth]{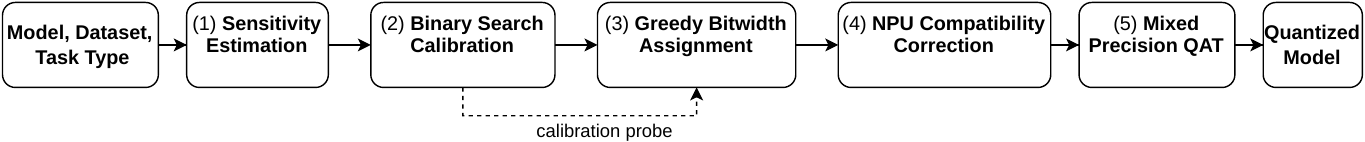}
  \caption{HAMP pipeline. Step (2) uses calibration as a fast proxy at each binary search step to find the minimum $B_{\text{avg}}$ meeting threshold $\delta$. Full mixed-precision QAT training (step 5) runs only once after the optimal
  $B_{\text{avg}}$ is selected.}
  \label{fig:pipeline}
  \end{figure*}

HAMP consists of five sequential components as shown in Figure~\ref{fig:pipeline}. 
\begin{enumerate}
    \item Layer wise sensitivity estimation
    \item Hardware-constrained greedy bitwidth assignment
    \item Automatic average bitwidth calibration
    \item Sensitivity guided NPU compatibility correction
    \item Mixed-precision QAT training
\end{enumerate}

\subsection{Layer-wise sensitivity estimation}
The sensitivity of a layer quantifies the loss change when the layer's weights are perturbed by quantization. We use the largest eigenvalue $\lambda_{\max}$ of the Hessian of the loss $\mathcal{L}$ with respect to the layer weights $W_{i}$ as a sensitivity measure. We estimate $\lambda_{\max}$ using the Power Iteration method as in HAWQ \cite{hawq}. We need only a single batch of data for initial loss calculation. Unlike HAWQ \cite{hawq}, which computes sensitivity block wise and divides it across constituent layers, we compute sensitivity independently for each layer. For compact resource constrained edge AI systems, block wise estimation conflates per layer sensitivity and causes over or under sensitization of individual layers. Layer wise estimation avoids this. Also, unlike the recursive recomputation performed in HAWQ \cite{hawq} we compute the sensitivities only once.

\subsection{Hardware Constrained Greedy Bitwidth Assignment}
    Given per-layer sensitivity scores ${s_i}$, parameter counts ${P_i}$, and a target average bitwidth $B_{\text{avg}}$, we assign bitwidths from $\mathcal{B} = \{2, 4, 8, 32\}$. Only $\{2, 4, 8\}$ are NPU-executable, layers assigned 32-bit are offloaded to the CPU.
  
  All layers are initialized to 2-bit. The total bit budget is $\text{Budget} = B_{\text{avg}} \times \sum_i P_i$ and the initial budget used is $\text{Budget}_{\text{used}} = 2 \times \sum_i P_i$. At each step, we only upgrade layers which lie under Budget. For each feasible upgrade from $b_i^{old}$ to $b_i^{new}$, we compute:

  $$\text{cost}_i = (b_i^{new} - b_i^{old}) \cdot P_i$$
  $$\text{reduction}_i = s_i \times  P_i \times  \bigl(4^{-b_i^{old}} - 4^{-b_i^{new}}\bigr)$$
  $$\text{Efficiency}_i = \text{reduction}_i/\text{cost}_i$$

  The term $(4^{-b_i^{old}} - 4^{-b_i^{new}})$ measures the decrease in quantization noise when upgrading from $b_i^{old}$ to $b_i^{new}$. The reduction term is the decrease in quantization noise weighted by layer sensitivity. We enforce diminishing returns using this term. Upgrading from 2-bit to 4-bit yields a greater noise reduction compared to upgrading from 8-bit to 32-bit. The layer with the highest efficiency is upgraded at each step. The algorithm terminates when no upgrade is possible within the remaining budget. The full procedure is given in Algorithm~\ref{alg:greedy}.
   
  \begin{algorithm}[tb]
     \caption{Hardware Constrained Greedy Bitwidth Assignment using Sensitivity}
     \label{alg:greedy}
  \begin{algorithmic}
     \STATE {\bfseries Input:} Sensitivity scores $\{s_i\}_{i=1}^{L}$, parameter counts
     $\{P_i\}_{i=1}^{L}$, target average bitwidth $B_{\text{avg}}$,
     $\mathcal{B} = \{2, 4, 8, 32\}$, L : No. of layers in the model with weights
     \STATE {\bfseries Output:} Bitwidth assignment $\{b_i\}_{i=1}^{L}$
     \STATE Initialize $b_i \leftarrow 2$ for all layers $i$
     \STATE $\text{Budget} \leftarrow B_{\text{avg}} \times \sum_{i=1}^{L} P_i$
     \STATE $\text{Budget}_{\text{used}} \leftarrow 2 \times \sum_{i=1}^{L} P_i$
     \WHILE{$\text{Budget}_{\text{used}} < \text{Budget}$}
     \STATE $i^* \leftarrow \text{None}$, $\;\text{best} \leftarrow -\infty$
     \FOR{{\bfseries each} layer $i$}
     \STATE $b_i^{new} \leftarrow$ next value above $b_i$ in $\mathcal{B}$
     \IF{$b_i^{new}$ does not exist}
     \STATE \textbf{continue}
     \ENDIF
     \STATE $\text{cost}_i \leftarrow (b_i^{new} - b_i) \times P_i$
     \IF{$\text{Budget}_{\text{used}} + \text{cost}_i > \text{Budget}$}
     \STATE \textbf{continue}
     \ENDIF
     \STATE $\text{reduction}_i \leftarrow s_i \times  P_i \times 
     \bigl(4^{-b_i} - 4^{-b_i^{new}}\bigr)$
     \STATE $\text{Efficiency}_i \leftarrow \text{reduction}_i \;/\; \text{cost}_i$
     \IF{$\text{Efficiency}_i > \text{best}$}
     \STATE $\text{best} \leftarrow \text{Efficiency}_i$, $\quad i^* \leftarrow i$
     \ENDIF
     \ENDFOR
     \IF{$i^* = \text{None}$}
     \STATE \textbf{break}
     \ENDIF
     \STATE $\text{Budget}_{\text{used}} \leftarrow \text{Budget}_{\text{used}} +
     (b_{i^*}^{new} - b_{i^*}) \times P_{i^*}$
     \STATE $b_{i^*} \leftarrow b_{i^*}^{new}$
     \ENDWHILE
     \STATE \textbf{return} $\{b_i\}_{i=1}^{L}$
  \end{algorithmic}
  \end{algorithm}

\subsection{Automatic Average Bitwidth Calibration}
Algorithm~\ref{alg:greedy} requires $B_{\text{avg}}$ as input. Rather than requiring the user to specify this, HAMP determines it automatically using binary search over calibration runs.

The search range is task-specific: $[2, 8]$ for classification and anomaly detection, $[2, 12]$ for regression, and $[2, 32]$ for forecasting. The binary search changes in steps of 1 to reduce binary search overhead. An accuracy threshold $\delta$ is derived from the float32 baseline metric $m_{\text{float}}$ using a task-specific tolerance $\tau$:
$$
  \delta =
  \begin{cases}
  m_{\text{float}} \cdot (1 - \tau) & \text{if higher is better (accuracy, } \text{R}^2 \text{score}\text{)} \\
  m_{\text{float}} \cdot (1 + \tau) & \text{if lower is better (MSE, SMAPE)}
  \end{cases}
  $$

  At each binary search step, Algorithm~\ref{alg:greedy} is applied with the candidate $B_{\text{avg}}$. The resulting model is calibrated and evaluated. The calibration metric is task specific. Accuracy for classification, coefficient of determination (R$^2$ score) for regression, reconstruction MSE for anomaly detection and Symmetric Mean Absolute Percentage Error (SMAPE) for forecasting. The binary search finds the minimum $B_{\text{avg}}$ whose calibration metric passes threshold $\delta$, yielding maximum compression without violating the accuracy constraint. The tolerance $\tau$ is preset per task and is configurable.

\subsection{Sensitivity guided NPU compatibility correction}
Layers assigned 32-bits are offloaded to the CPU. As the information at that particular stage needs to be transferred from CPU to NPU and vice-versa, a lot of cycles are wasted in packing and unpacking. This makes it necessary that we have as few layers in 32-bits as possible. The Algorithm~\ref{alg:greedy} produces the final bitwidth assignment independent of this constraint. To minimize CPU offloading, we probe each 32-bit layer for safe downgrading to 8-bit. 

  32-bit assigned layers are sorted by sensitivity in ascending order, as least-sensitive layers are most likely to tolerate downgrading without accuracy loss. A trial assignment is constructed where only that layer is set to 8-bit, the model is calibrated and evaluated, and the downgrade is permanently accepted if the metric passes threshold $\delta$. Each downgrade is cumulative, i.e., subsequent probes evaluate the model with all previously accepted downgrades applied. Only layers whose metric passes threshold are downgraded, rest is kept as it is. The full procedure is given in Algorithm~\ref{alg:correction}.

  \begin{algorithm}[tb]
     \caption{Sensitivity Guided Recursive Correction for 32-bit layers}
     \label{alg:correction}
  \begin{algorithmic}
     \STATE {\bfseries Input:} Bitwidth assignment $\{b_i\}$, sensitivity scores $\{s_i\}$, model $\mathcal{M}$, threshold $\delta$
     \STATE {\bfseries Output:} Corrected bitwidth assignment $\{b_i\}$
     \IF{no layer has $b_i = 32$}
     \STATE \textbf{return} $\{b_i\}$
     \ENDIF
     \STATE $\mathcal{L}_{32} \leftarrow \{i : b_i = 32\}$ sorted by $s_i$ ascending
     \FOR{{\bfseries each} layer $i$ in $\mathcal{L}_{32}$}
     \STATE $\{b_j^{\text{trial}}\} \leftarrow \{b_j\}$ with $b_i^{\text{trial}}
     \leftarrow 8$
     \STATE $\text{metric} \leftarrow
     \textsc{CalibrateAndEvaluate}(\mathcal{M},\;\{b_j^{\text{trial}}\})$
     \IF{metric passes $\delta$}
     \STATE $b_i \leftarrow 8$
     \ENDIF
     \ENDFOR
     \STATE \textbf{return} $\{b_i\}$
  \end{algorithmic}
  \end{algorithm}

\begin{figure*}[t]                     
      \centering
      \includegraphics[width=\textwidth]{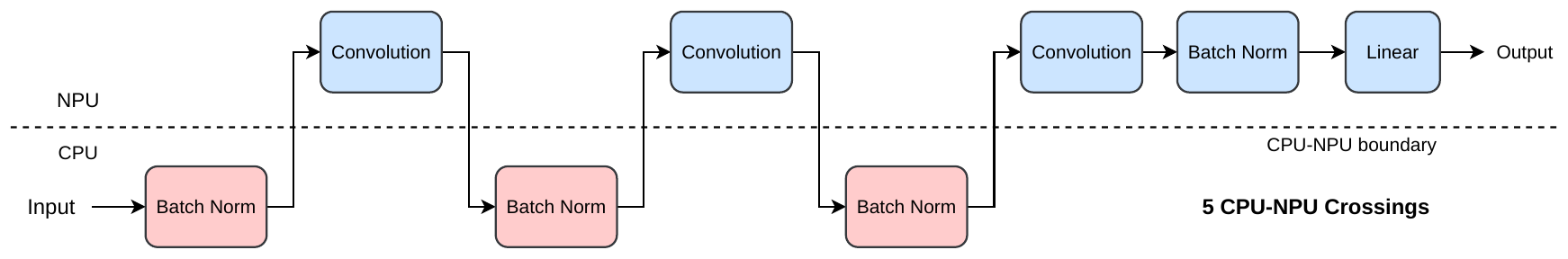}
      \begin{flushleft}
      {\small \textbf{(a)} Without NPU correction: 3 BatchNorm layers
      execute on CPU causing 5 CPU-NPU boundary crossings
      per inference}
      \end{flushleft}
      \vspace{0.3cm}
      \includegraphics[width=\textwidth]{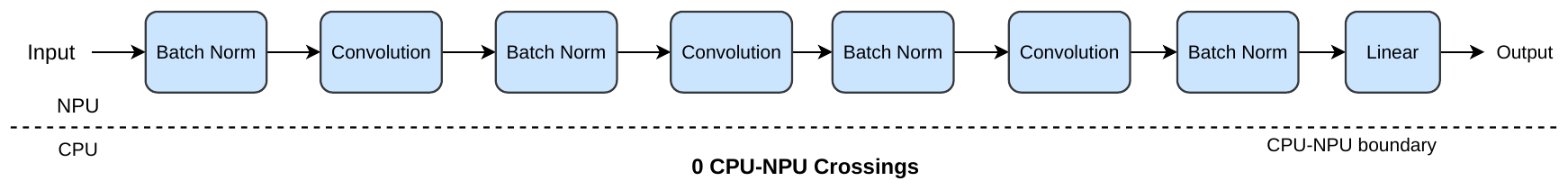}
      \begin{flushleft}
      {\small \textbf{(b)} With NPU correction: all 3 BatchNorm layers downgraded to 8bits, eliminating all boundary crossings}
      \end{flushleft}
      \caption{Effect of NPU compatibility correction
      (Algorithm~\ref{alg:correction}) on Grid Fault Detection.
      HAMP's sensitivity-guided correction probes 32-bit CPU offloaded layers for downgrading to 8-bits, minimizing CPU-NPU crossings}
      \label{fig:npu_correction}
  \end{figure*}

Figure~\ref{fig:npu_correction} illustrates the effect of Algorithm~\ref{alg:correction} on a Grid Fault Detection model. Without NPU compatibility correction, three Batch Norm layers are assigned 32 bit precision and execute on the CPU. This creates 5 CPU-NPU boundary crossings per inference. After NPU compatibility correction, all the three layers are downgraded to 8-bits and eliminates all boundary crossings. The whole model executes solely on the NPU.

\subsection{Mixed precision QAT Training}
 Given the final bitwidth assignment, fake quantization nodes are inserted at each layer's assigned bitwidth. Layers assigned 8-bit, 4-bit, or 2-bit are quantized and execute on the NPU whereas layers assigned 32-bit remain in float and execute on the CPU. The model is trained and inference is done at the edge AI device.

\section{Experiments}
\subsection{Experimental Setup}
\textbf{Hardware:} All experiments are conducted on the Texas Instruments LAUNCHXL-F28P55X and MSPM0G5187 microcontrollers. These were chosen as they have dedicated NPUs and were readily available. The NPUs support weights quantized to \{2, 4, 8\} bits and the other layers are offloaded to the CPU and kept at 32-bits. 

\textbf{Datasets:} We evaluate HAMP on 23 industrially available datasets spanning four tasks: 12 classification, 5 regression, 3 anomaly detection and 3 forecasting. Table~\ref{tab:datasets} summarizes each dataset and model parameters. The MLPerf Tiny benchmark \cite{mlperf} datasets serve as reference benchmark. 

\begin{table}[h]
  \caption{Industrial evaluation datasets}
  \label{tab:datasets}
  \centering
  \resizebox{\columnwidth}{!}{
  \small
  \setlength{\tabcolsep}{3pt}
  \begin{tabular}{llccc}
  \toprule
  Dataset & Task & Variables & Classes/Outputs & Model Params. \\
  \midrule
  Washing Machine Load  & Regression    & 6  & 1   & 10,429 \\
  MOSFET Temp.\         & Regression    & 43 & 1   & 2,095  \\
  Induction Motor Speed & Regression    & 11 & 1         & 887  \\
  Generic TS Regr.\     & Regression    & 1 & 1               & 1,803  \\
  Torque Measurement    & Regression    & 10 & 1        & 4,525  \\
  \midrule
  Blower Imbalance      & Classification & 3 & 2               & 960  \\
  WISDM Activity        & Classification & 3 & 6               & 900  \\
  DC Arc Fault          & Classification & 1 & 2               & 12,580  \\
  Grid Fault Detection  & Classification & 1 & 5               & 927  \\
  Motor Bearing Fault   & Classification & 3 & 6               & 1,028  \\
  NILM Appliance        & Classification & 5 & 4               & 12,878  \\
  PLAID NILM            & Classification & 2 & 11               & 13,207  \\
  ECG Classification    & Classification & 1 & 2               & 3,692  \\
  Fan Blade Fault       & Classification & 3 & 4               & 3,842  \\
  Electrical Fault      & Classification & 6 & 6               & 1,086  \\
  Grid Stability        & Classification & 6 & 2               & 1,018  \\
  Generic TS Class.\    & Classification & 1 & 3               & 893  \\
  \midrule
  PMSM Rotor Temp.\     & Forecasting   & 6 & 1               & 521  \\
  HVAC Forecast         & Forecasting   & 3 & 1               & 611  \\
  Generic TS Forecast   & Forecasting   & 1 & 1               & 542  \\
  \midrule
  Generic TS Anomaly    & Anomaly Det.  & 1 & 2  & 16,705  \\
  DC Arc Fault Anomaly          & Anomaly Det.  & 1 & 2  & 16,705  \\
  Fan Blade Anomaly     & Anomaly Det.  & 3 & 2 & 16,803  \\
  \bottomrule
  \end{tabular}}
  \end{table}

\textbf{Models:} For the MLPerf Tiny benchmarks \cite{mlperf} we use the standard reference models, ResNet8 \cite{resnet8} for CIFAR-10 \cite{cifar10}, MobileNet-V1 \cite{mobilenetv1} for Visual Wake Words \cite{vvw}, DS-CNN \cite{dscnn} for Keyword Spotting task on the Google Speech Commands Dataset \cite{google_speech_command}. For the 23 industrial datasets, we use task specific CNN and linear models with 521 parameters to 16,803 parameters. These models are chosen so that they are within the MCU memory constraints and perform well on Float32, so that a good comparison can be made.

\textbf{Baselines:} We compare HAMP against Float32, uniform 8-bit QAT, uniform 4-bit QAT and PTQ models. 

\textbf{Metrics: } On-device inference time is measured in milliseconds (ms), SRAM usage in KiloBytes (KB), Flash usage in KiloBytes (KB). They are directly measured on the MCU. Task specific metrics are top-1\% accuracy for classification, R$^2$ score for regression, accuracy for anomaly detection, SMAPE (in \%) for forecasting.

  \subsection{Regression}

  Table~\ref{tab:regression} shows the on device R$^2$ scores across five regression datasets. 

    \begin{table}[ht]                      
    \caption{Regression results (R$^2$ score)
    HAMP avg.\ bitwidth in parentheses, ``Fail'' : ONNX export failure due to scale overflow}                       
    \label{tab:regression}
    \centering
    \resizebox{\columnwidth}{!}{
    \begin{tabular}{llrrrrr}
    \toprule
    Dataset  & Float32 & PTQ & QAT-8b & QAT-4b & HAMP \\
    \midrule
    Washing Machine Load & 0.99 & -0.83 & -172  & Fail & \textbf{0.99} \scriptsize{(7.9b)} \\
    MOSFET Temp. & 0.97 & 0.90 & 0.95  & 0.73 & 0.95 \scriptsize{(8.0b)} \\
    Induction Motor Speed & 0.98 & 0.98 & 0.97  & 0.96 & \textbf{0.98} \scriptsize{(8.0b)} \\
    Generic TS Regr.        & 0.96 & 0.65 & 0.90  & 0.96 & \textbf{0.96} \scriptsize{(7.9b)}  \\
    Torque Measurement     & 0.99 & 0.96 & 0.90  & 0.92 & 0.96 \scriptsize{(8.0b)}          \\
    \bottomrule
    \end{tabular}}
    \end{table}

\begin{figure}[t]
      \centering
      \includegraphics[width=\columnwidth]{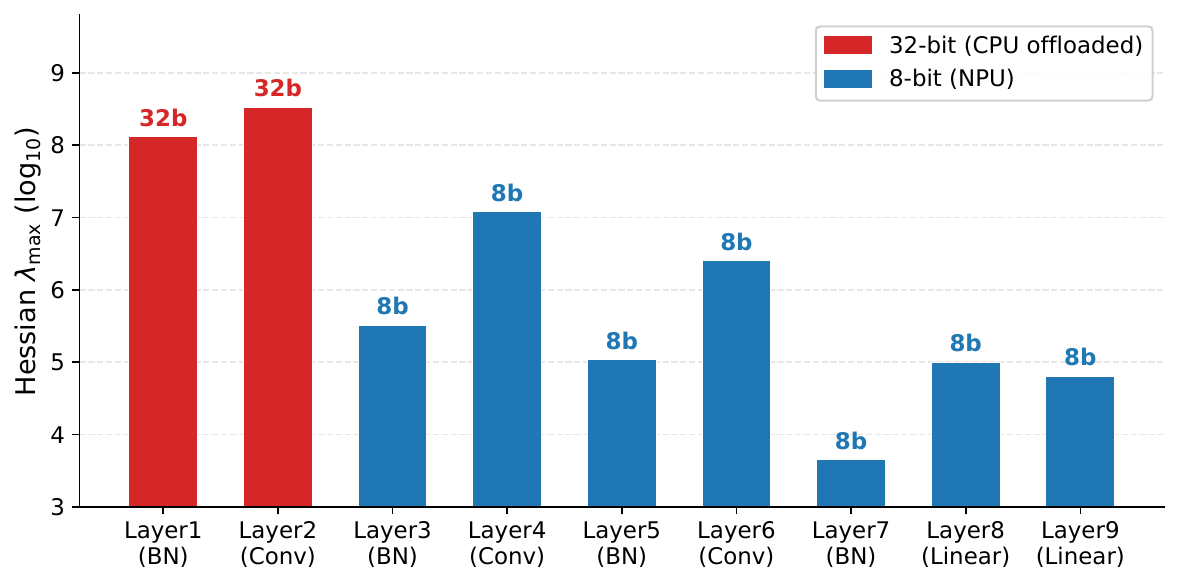}
      \caption{Hessian $\lambda_{\max}$ per layer for Washing Machine load weighing dataset
      (log$_{10}$ scale, layers in execution order). Layer~1 (BN) and Layer~2 (Conv) exhibit eigenvalues ${\approx}10^3\times$ larger than all remaining layers. HAMP assigns these layers 32-bit precision (CPU offloaded); removing either collapses R$^2$ to $-26{,}745$ and $0.764$ respectively. All other layers are assigned 8-bit NPU executable precision. Uniform 8-bit QAT assigns all layers identically, failing to protect these critical layers and yielding
      R$^2 = -172$.}
      \label{fig:wm_sensitivity}
  \end{figure}

  The most striking result is the washing machine load estimation task. PTQ, uniform 8-bit QAT, and uniform 4-bit QAT all fail completely on this dataset, negative R$^2$ score. HAMP recovers R$^2 = 0.99$ matching the float32 baseline at a 7.9 average bitwidth. On analyzing the layer wise Hessian eigenvalues we observe that the first and second layers have eigenvalues orders of magnitude larger than the other layers. We can observe this disparity in Figure~\ref{fig:wm_sensitivity}. HAMP assigns them higher precision.

  On MOSFET temperature prediction, uniform 4-bit QAT degrades R$^2$ from 0.97 to 0.73. HAMP selects an 8 average bitwidth. It promotes the most sensitive layer (first convolution layer) and achieves R$^2 = 0.95$.

  \subsection{Classification}

  Table~\ref{tab:classification} shows the on device top-1 accuracy across twelve classification datasets.
  
  \begin{table}[ht]
  \caption{Classification results (top-1 accuracy \%).
  HAMP average bitwidth in parentheses}
  \label{tab:classification}
  \centering
  \resizebox{\columnwidth}{!}{
  \small
  \setlength{\tabcolsep}{4pt}
  \begin{tabular}{llrrrrr}
  \toprule
  Dataset  & Float32 & PTQ & QAT-8b & QAT-4b & HAMP \\
  \midrule
  Blower Imbalance  & 99.46 & 99.40 & 99.40 & 99.48 & 98.85 \scriptsize{(3.0b)} \\
  WISDM Activity    & 89.15 & 88.85 & 88.76 & 90.26 & 89.01 \scriptsize{(3.0b)} \\
  DC Arc Fault         & 94.57 & 94.43 & 94.63 & 95.01 & 94.37 \scriptsize{(3.0b)} \\
  Grid Fault Detect.        & 90.19 & 89.81 & 90.96 & 88.27 & \textbf{92.31} \scriptsize{(5.8b)} \\
  Motor Bearing Fault     & 99.58 & 99.18 & 99.69 & 98.72 & 99.50 \scriptsize{(6.0b)} \\
  NILM Appliance          & 100 & 99.55 & 100 & 100 & 99.10 \scriptsize{(3.0b)} \\
  PLAID NILM             & 98.28 & 98.08 & 98.24 & 98.13 & 97.78 \scriptsize{(4.9b)} \\
  ECG Classification      & 97.61 & 97.61 & 97.41 & 98.01 & 97.61 \scriptsize{(4.0b)} \\
  Fan Blade Fault     & 100 & 100 & 100 & 100 & 100 \scriptsize{(3.0b)} \\
  Electrical Fault        & 100 & 100 & 100 & 100 & 100  \scriptsize{(2.0b)} \\
  Grid Stability          & 100 & 100 & 100 & 100 & 100  \scriptsize{(4.0b)} \\
  Generic TS Class.       & 100 & 100 & 100 & 100 & 100 \scriptsize{(3.0b)} \\
  \bottomrule
  \end{tabular}}
  \end{table}

On Electrical Fault, Grid Stability, Generic Timeseries Classification, Fan Blade Fault HAMP achieves 100\% top-1 accuracy at only 2 to 4 bit averages. Hence, it matches all other methods and delivers upto $4\times$ weight compression over uniform 8-bit QAT. On Grid Fault Detection dataset, HAMP (92.31\%) performs better than float32 baseline (90.19\%) and uniform 8-bit QAT (90.96\%) at 5.8 average bitwidth. This shows that the sensitivity guided assignment promotes the sensitive layer and compresses the less sensitive layers. 

Across all twelve datasets, HAMP stays within 1.5\% of the float32 baseline while consistently selecting average bitwidth at most 6. 

  \subsection{Forecasting}
We use Symmetric Mean Absolute Percentage Error as a metric to determine forecasting performance.\\ SMAPE (\%) $= \frac{100}{n}\sum_{i=1}^{n}
  \frac{|y_i - \hat{y}_i|}{(y_i + \hat{y}_i)/2}$, where $y_i$ is the ground truth, $\hat{y}_i$ is the predicted value, n is number of samples. 
  
  Table~\ref{tab:forecasting} shows the on device SMAPE (in \%) across three forecasting datasets.

  \begin{table}[ht]
  \caption{Forecasting results (SMAPE \%, lower is better)}
  \label{tab:forecasting}
  \centering
\resizebox{\columnwidth}{!}{
  \small
  \setlength{\tabcolsep}{4pt}
  \begin{tabular}{lrrrrr}
  \toprule
  Dataset & Float32 & PTQ & QAT-8b & QAT-4b & HAMP \\
  \midrule
  PMSM Rotor Temp.   & 0.12 & 6.88  & 7.35  & 7.12  & 0.12 \scriptsize{(32b)}\\
  HVAC Forecast      & 0.30 & 0.85 & 0.79 & 0.79  & 0.87 \scriptsize{(4.1b)} \\
  Generic TS Forecast& 0.60 & 128.1 & 0.65  & 2.69 & 0.68 \scriptsize{(5.2b)} \\
  \bottomrule
  \end{tabular}}
  \end{table}

In PMSM Rotor Temperature dataset, we observe that HAMP correctly recovers float32 SMAPE, the calibration step correctly determines that none of the layers bitwidths can be reduced and it falls back to the default 32-bit layers. This also demonstrates the safety guarantee and that it does not violate the user specified tolerance values. 

In Generic Timeseries Forecasting dataset, HAMP is able to achieve comparable SMAPE to float32 baseline. HAMP correctly determines that the last linear layer is sensitive and keeps it in 32 bits and rest of the layers are quantized to 4 bits. In HVAC Forecasting dataset, HAMP provides comparable results to uniform 8-bit QAT while providing nearly $1.95\times$ bitwidth compression.
  
  \subsection{Anomaly Detection}

  Table~\ref{tab:anomaly} shows the on device accuracy (in \%) across three anomaly detection datasets
  
\begin{table}[ht]            
    \caption{Anomaly detection results. Accuracy (in \%), Static thresholds are used across quantized models}          
    \label{tab:anomaly}                                
    \centering                                         
    \resizebox{\columnwidth}{!}{                       
    \small                                             
    \setlength{\tabcolsep}{4pt}
    \begin{tabular}{lrrrrr}
    \toprule
    Dataset & Float32 & PTQ & QAT-8b & QAT-4b & HAMP \\
    \midrule
    Generic TS Anomaly & 99.99 & 99.91 & 99.97 & 57.45 & 99.98 \scriptsize{(8.0b)} \\
    DC Arc Fault Anomaly       & 99.99 & 99.72 & 99.55 & 94.16 & 99.97 \scriptsize{(8.0b)} \\
    Fan Blade Anomaly  & 99.98 & 95.78 & 95.97 & 87.42 & 96.08 \scriptsize{(8.0b)} \\
    \bottomrule
    \end{tabular}}
  \end{table}

  On all three anomaly detection datasets, HAMP matches or exceeds uniform 8 bit QAT accuracy. HAMP achieves 96.08\% at 8.0 average bitwidth on Fan Blade Anomaly dataset, 99.97\% on DC Arc Fault and 99.98\% on Generic TS Anomaly datasets. On all three datasets, the average bitwidth selected is 8, demonstrating that anomaly detection tasks require higher precision than classification tasks due to their sensitivity to reconstruction error thresholds. All quantized models are evaluated using static thresholds which are optimized for float32 model for fair comparison.

\subsection{MLPerf Tiny Benchmark}
  \label{sec:mlperf}

  Table~\ref{tab:mlperf} shows HAMP's performance on three MLPerf Tiny benchmark \cite{mlperf} datasets evaluated on the MSPM0G5187 MCU. We use the standard reference models. We observe that HAMP automatically selects 4-bit average bitwidths on all three datasets. It achieves accuracy within 1.02\% of uniform 8-bit QAT. Also, we observe that we obtain about $2\times$ weight compression compared to uniform 8-bit QAT. On Visual Wake Words dataset, HAMP performs better than uniform 8-bit QAT at 4-bit average. On CIFAR-10 dataset, 4-bit uniform QAT achieves 88.03\% accuracy and 2-bit uniform QAT degrades to 71.48\%. HAMP identifies 4-bit as the minimum feasible average bitwidth recovering to 88.22\% accuracy. On Visual Wake Words dataset, 2-bit uniform QAT degrades to 69.24\% while HAMP achieves 81.88\% at 4-bit average. On Keyword Spotting task, uniform 2-bit QAT reduces to 89.44\% and HAMP recovers to 94.18\% at 4-bit average.

  \paragraph{Layer-wise bit allocation on Visual Wake Words Dataset}                                 
  Table~\ref{tab:vww_alloc} shows HAMP's bit allocation on MobileNet-V1 for Visual Wake Words Dataset. The stem\_Conv2D block ($\lambda_{\max} = 182.6$) has the highest sensitivity and earlier blocks have sensitivity in the range of 6.5 to 50.6. The layers are assigned 8-bit precision. The middle blocks are assigned 4 bit. The later depthwise convolution and batchnorm layers have sensitivity less than 0.12 are assigned 2 bits. The classifier layer is also assigned 8 bits as its eigenvalue is 11.8 and it exceeds most intermediate layers in sensitivity. This illustrates the sensitivity aware bit assignment of HAMP. The sensitivity provides a proxy for the earlier feature extraction and final classifier layer and are kept at higher precision whereas the intermediate layers are less sensitive and are assigned to lower bitwidth precisions.

  \begin{table}[h]
  \caption{HAMP layer-wise bit allocation on MobileNet-V1 for Visual Wake Words (avg.\ bitwidth: 4, 81.88\% accuracy).}
  \label{tab:vww_alloc}
  \centering
  \small
  \begin{tabular}{llrr}
  \toprule
  Layer & Type & Bits & $\lambda_{\max}$ range \\
  \midrule
  stem.0           & Conv2d (input)   & 8 & 182.6 \\
  blocks.0--3      & DW+PW Conv       & 8 & 6.5 to 50.6 \\
  blocks.4--9      & DW+PW Conv       & 4 & 0.04 to 8.7 \\
  blocks.10--12    & DW Conv          & 2 & 0.05 to 0.12 \\
  blocks.7--12 BN  & BatchNorm        & 2 & $<$0.10 \\
  head.2           & Linear (output)  & 8 & 11.8 \\
  \bottomrule
  \end{tabular}
  \end{table}

  \begin{table*}[ht]
  \caption{MLPerf Tiny benchmark results (top-1 accuracy \%).
  HAMP avg.\ bitwidth in parentheses.}
  \label{tab:mlperf}
  \centering
  \begin{tabular}{llrrrrrr}
  \toprule
  Benchmark & Model & Float32 & PTQ & QAT-8b & QAT-4b & QAT-2b & HAMP \\
  \midrule
  CIFAR-10       & ResNet-8  & 88.95 & 88.74 & 88.77 & 88.03  & 71.48
                 & 88.22 \scriptsize{(4.0b)} \\
  Keyword Spotting & DS-CNN       & 95.25 & 94.81 & 94.89 & 94.82 & 89.44
                 & 94.18 \scriptsize{(4.0b)} \\
  Visual Wake Words & MobileNet-V1 & 83.96 & 77.02  & 80.86 & 80.04 & 
                 69.24 & 81.88 \scriptsize{(4.0b)} \\
  \bottomrule
  \end{tabular}
  \end{table*}

% \subsection{ImageNet Dataset Performance Comparison}
  \subsection{Hardware Efficiency}   
    Table~\ref{tab:hardware} shows the on-device inference speedup, SRAM reduction and Flash reduction of HAMP vs.\ uniform 8-bit QAT, measured on the  LAUNCHXL-F28P55X MCU. 

\begin{table}[t]                                                     
  \caption{Hardware efficiency on LAUNCHXL-F28P55X. Inference speedup, RAM and Flash reduction of HAMP vs.\ uniform 8-bit QAT}      
  \label{tab:hardware}                                                 
  \centering                 
  \resizebox{\columnwidth}{!}{           
  \begin{tabular}{lrrr}                     
  \toprule           
  Dataset & Inf.\ speedup & SRAM red. & Flash red. \\
          &vs.\ QAT-8b  & vs.\ QAT-8b   & vs.\ QAT-8b \\
  \midrule
  Washing Machine Load   & 0.21 $\times$ & 0.58$\times$ &0.71$\times$ \\
  MOSFET Temp.\         &  1.0 $\times$ & 1.0$\times$ & 1.0$\times$ \\
  Induction Motor Speed    & 1.0 $\times$ & 1.0$\times$ & 1.0$\times$ \\
  Generic TS Regr.\   &  1.0 $\times$ & 1.0$\times$ & 1.0$\times$ \\
  Torque Measurement     & 0.69 $\times$ & 1.0$\times$ & 0.84$\times$ \\
  Blower Imbalance   & 1.17 $\times$ & 1.0$\times$ & 1.18$\times$ \\
  WISDM Activity & 1.08 $\times$ & 1.0$\times$ & 1.17$\times$ \\
  DC Arc Fault       & 1.73 $\times$ & 1.01$\times$ & 1.72$\times$ \\
  Grid Fault Detec.\   & 1.05 $\times$ & 1.0$\times$ & 0.96$\times$ \\
  Motor Bearing Fault   & 1.04 $\times$& 1.0$\times$ & 0.96$\times$ \\
  NILM Appliance   & 1.38 $\times$ & 1.04$\times$ & 1.72$\times$ \\
  PLAID NILM   & 1.24 $\times$ & 1.04$\times$ & 1.26$\times$ \\
  ECG Classification   & 1.25 $\times$ & 1.0$\times$ & 1.31$\times$ \\

  Fan Blade Fault   &  1.13 $\times$ & 1.0$\times$ & 1.29$\times$ \\

  Electrical Fault  & 1.36 $\times$ & 1.0$\times$ & 1.20$\times$ \\

    Grid Stability &  1.03 $\times$ & 1.0$\times$ & 1.18$\times$ \\

Generic TS Class.\ & 1.25 $\times$ & 0.80$\times$ & 1.09$\times$ \\  
PMSM Rotor Temp.\  & 1.0 $\times$ & 0.98$\times$ & 0.98$\times$ \\  
HVAC Forecast & 1.0 $\times$ & 1.0$\times$ & 1.0$\times$ \\  
Generic TS Forecast  & 1.0 $\times$ & 1.0$\times$ & 1.0$\times$ \\  
Generic TS Anomaly  & 1.0 $\times$ & 0.98$\times$ & 1.08$\times$ \\

  \bottomrule
  \end{tabular}}
  \end{table}
  \noindent

\paragraph{NPU microcode overhead at lower bitwidths}
On the LAUNCHXL-F28P55X, 8-bit convolutional layers execute in a single step directly on the NPU. In contrast, 2-bit and 4-bit convolutional layers require an additional preprocessing step. This step rearranges the input activations into the format required for lower bit NPU execution. The setup overhead offsets the compute savings from the lower bitwidths. This explains why the inference speedups are below the theoretical 4$\times$ or 8$\times$ that pure weight compression suggests. Flash savings are also moderated because all bitwidths share the same microcode footprint per layer. Only the weight parameters differ between different bitwidth layers. SRAM reduction is dominated by 8-bit activation buffers. All activations remain at 8-bit regardless of weight bitwidth as the NPU supports only 8-bit activations. 
    
    \paragraph{Classification: Inference Speedup and Flash reduction}
    On classification datasets, HAMP selects average bitwidths between 2 and 6 bits. We observe inference speedup from $1.03 \times$ (Grid Stability, 4.0b) to $1.73 \times$ (DC Arc Fault, 3.0b). The speedup is correlated with the bitwidth reduction. At 2 to 3 bits, the reduction in weight parameter outweights the setup overhead costs. As the average bitwidth approaches 6, the margin over uniform 8-bit QAT narrows down. Flash reduction ranges from $1.09\times$ (Generic TS Classification, 3.0b) to $1.72\times$ (DC Arc Fault and NILM Appliance, both 3.0b). This reduction is driven by the reduction in weight size. SRAM reduction remains at about $1.0\times$ across most classification datasets. This is consistent as SRAM is dominated by the activation bitwidths. We do observe marginal SRAM increase on Generic TS Classification ($0.80\times$ reduction) due to the rearrangement buffer.

    \paragraph{Regression: Hardware cost of Accuracy recovery}
   On regression datasets, HAMP selects an average bitwidth of about 8 to satisfy the R$^2$ score thresholds. This requires a few most sensitive layers to be assigned 32-bits and are offloaded to the CPU. Each NPU--CPU boundary crossing requires packing and unpacking of data. This consumes cycles proportional to the input and output size of the layers. Washing Machine Load Weighing (7.9b avg) exhibits about $0.21\times$ inference speedup relative to uniform 8-bit QAT. This is because the initial Batch Norm and Convolution layers in Washing Machine Load Weighing is 32 bits. SRAM increase on Washing Machine Load Weighing ($0.58\times$ SRAM reduction) illustrates the additional CPU and NPU transfer buffers required for 32-bit offloaded layers. This overhead is the hardware cost of accuracy recovery. As shown in Table~\ref{tab:regression}, uniform 8-bit QAT reduces R$^2$ from $0.99$ to $-172$ on this dataset, while HAMP recovers R$^2 = 0.99$.

    \paragraph{Summary}
  HAMP achieves up to $1.73\times$ inference speedup and $1.72\times$
  Flash reduction vs.\ uniform 8-bit QAT on classification tasks. The gains are bounded below their theoretical maximum by fixed per-layer instruction overheads, and the layer preparation rearrangement costs incurred by 2-bit and 4-bit layers. On regression tasks, we observe that HAMP is able to recover accuracy at the cost of inference overhead due to CPU offloading. Compared to float32 baselines, HAMP achieves $1.3\times$ to $5.5\times$ SRAM reduction across classification datasets due to the transition from 32-bit activations to 8-bit activations which are offloaded to NPU.

  \subsection{Ablation Studies}
  \label{sec:ablation}

  Table~\ref{tab:ablation} shows the effect of removing each HAMP component on four representative datasets spanning classification (DC Arc Fault, Grid Fault Detection), forecasting (Generic TS Forecast), and regression (Washing Machine Load Weighing).

  \begin{table*}[ht]
  \caption{Ablation results. Metric: accuracy (\%) for classification, SMAPE (\%) for forecasting, R$^2$ score for regression. Avg bw = average bitwidth selected by experiment}
  \label{tab:ablation}
  \centering

  \begin{tabular}{lrrrrrrrr}
  \toprule
  & \multicolumn{2}{c}{DC Arc Fault}
  & \multicolumn{2}{c}{Grid Fault Detection}
  & \multicolumn{2}{c}{Generic TS Forecast}
  & \multicolumn{2}{c}{Washing Machine Load.} \\
  \cmidrule(lr){2-3}\cmidrule(lr){4-5}\cmidrule(lr){6-7}\cmidrule(lr){8-9}
  Method & Metric & Avg bw & Metric & Avg bw & Metric & Avg bw & Metric & Avg bw \\
  \midrule
  HAMP & 94.37 & 3.0 & 92.31 & 5.8 & 0.68 & 5.2 & 0.99 & 7.9 \\
  \midrule
  Random sensitivity     & 94.75 & 5.0 & 85.96 & 8.0 & 2.69 & 4.0 & 0.95 & 8.69 \\
  Block-wise sensitivity & 94.72 & 4.0 & 85.77 & 8.0 & 2.69 & 4.0 & 0.95 & 8.69 \\
  Top-K assignment       & 65.93 & 4.0 & 63.27 & 8.0 & 2.69 & 4.0 & $-1.82$ & 7.83 \\
  Fixed bitwidth 4      & 95.19 & 4.0 & 65.19 & 4.0 & 2.69 & 4.0 & Fail & 3.97 \\
  Fixed bitwidth 6      & 94.81 & 6.0 & 59.42 & 5.86 & 0.69 & 5.22 & 0.86 & 5.81 \\
  \bottomrule
  \end{tabular}
  \end{table*}

  \paragraph{Greedy efficiency (Top-K Approach).}
  In order to test the efficiency of the Greedy bitwidth assignment, we compare the results with a top-K sensitivity approach. The top-K approach prioritizes layers based only on their sensitivity rank. We observe that the bit budget is exhausted by large parameter, moderately sensitive layers and the critical layers are assigned 2-bit.  On DC Arc Fault, accuracy collapses from 94.37\% to 65.93\%. On Grid Fault Detection from 92.31\% to 63.27\% and on Washing Machine Load Weighing, R$^2$ score drops from 0.99 to $-1.82$. This illustrates that the efficiency metric $\text{reduction}_i / \text{cost}_i$ prevents this by prioritizing sensitivity reduction per bit spent.

  \paragraph{Hessian sensitivity vs.\ random and block-wise sensitivity}
  We observe that both random sensitivity and block-wise sensitivity methods require higher average bitwidths than HAMP to meet the thresholds and do not meet the results in Generic TS Forecasting dataset. In block-wise sensitivity, layers are grouped into blocks and blocks are assigned the maximum eigenvalue. On DC Arc Fault dataset, HAMP needs 3-bits while random and block-wise need 5-bits and 4-bits respectively to achieve comparable accuracy. On Washing Machine load weighing dataset, both require 8.69 bits vs.\ HAMP's 7.9 bits. This experiment illustrates that the key benefit of per-layer sensitivity estimation enables tighter bit allocation and provides better compression while maintaining comparable accuracy. For example, block-wise estimation conflates the sensitivity of a Convolution layer with a co-located BatchNorm layers (e.g. Convolution eigenvalue of 18.9 vs. BatcNorm eigenvalue of 0.20), causing the BN layer inherit larger eigenvalue and assigned a larger bitwidth than required.
  
  \paragraph{Binary search vs.\ fixed bitwidth.}

  Binary search removes the manual cost of assigning appropriate average bitwidths. On the washing machine load weighing dataset, when a average bitwidth of 4 is used, it fails to deploy due to scale overflow. On Grid Fault dataset, the accuracy reduces to 65.19\%. This shows that 4-bit average is insufficient for both of these datasets. When we use a fixed average bitwidth of 6-bits, DC Arc Fault and Generic TS Forecast produce comparable results to HAMP. However it fails on Grid Fault Detection 59.42\% at an average bitwidth of 5.86. HAMP provides 92.31\% at 5.8 average bitwidth. HAMP estimates that an average bitwidth of 8 is required for Grid Fault detection initially (finally uses 5.8 average bitwidth). This provides a larger budget. The critical Convolution layer is able to afford to upgrade to 8 bits. As the bitwidth is fixed to 6 in the Fixed bitwidth 6 experiment, this layer is forced to stay at 4 bits. This shows that even though both use nearly identical average bitwidths, due to poor assignment of layers the results are drastic. Binary search requires less calibration runs per dataset compared to an exhaustive sweep.

  \paragraph{NPU compatibility correction.}
  Algorithm~\ref{alg:correction} probes 32-bit layers for safe downgrade to 8-bit so that they can be offloaded to NPU. On Grid Fault Detection dataset, the greedy algorithm assigns 3 layers to 32-bits at average bitwidth of 7. The NPU compatibility correction downgrades all the 3 layers to 8-bits while conserving accuracy and reduces the average bitwidth used to 6.21. Figure~\ref{fig:npu_correction} illustrates this. On the washing machine load weighing dataset, initially 5 layers are assigned 32-bitwidth by the greedy algorithm. The NPU compatibility correction downgrades 3 of these layers. Second convolution layer, second batchnorm layer and the last linear layer are downgraded from 32-bits to 8-bits. This leaves only the first input batch norm and first convolution layer at 32 bits. These are two of the most sensitive layers. If we downgrade the input batch norm layer, it causes the R$^2$ score to collapse to $-26,745$ and downgrading the first convolution layer causes R$^2$ score to reduce to $0.764$. The DC Arc Fault and Generic TS Forecast datasets do not have any layers assigned 32bits by the Greedy algorithm. Hence there is no effect by the correction step. This correction is important as it reduces the CPU-NPU boundary crossings and reduces the inference overhead as shown in Table~\ref{tab:hardware}. 

  \subsection{Computational Overhead}

  HAMP introduces sensitivity estimation and binary search calibration as two additional computational steps over uniform QAT. Sensitivity estimation is done using the power iteration method \cite{hawq} and requires one forward pass and two backward gradient computations. For a model with L weight layers, each sensitivity estimation step performs L forward passes and 2L backward gradient passes. These computations are done only on a single batch of data. We need adequate number of steps for the power iteration to converge. If N passes of power iteration are computed we have a total of NL forward passes and 2NL steps of backward gradient computations. For MCU scale models with less number of layers, this is equivalent to a few training epochs.

  Binary search requires at most $\lceil\log_2(R)\rceil$ calibration passes, where $R$ is the task specific search range. ($R\!=\!6$) for classification and anomaly detection, ($R\!=\!10$) for regression and ($R\!=\!30$) for forecasting. Each calibration step performs forward pass only. This makes it significantly faster compared to training a full QAT model. The NPU compatibility correction adds at most $K_{32}$ additional calibration steps where $K_{32}$ is the number of 32-bit assigned layers. Full QAT training runs only once.

  Table~\ref{tab:overhead} shows the number of times NPU correction and calibration calls are made on three representative datasets. We observe that DC Arc Fault classification dataset makes a total of 4 calibration passes, Washing Machine load weighing makes 6 calibration passes and Generic TS Forecasting Dataset makes 5 calibration passes.

  \begin{table}[h]
  \caption{Binary search and NPU correction calibration pass counts on three datasets}
  \label{tab:overhead}
  \centering
  \small
    \resizebox{\columnwidth}{!}{
  \begin{tabular}{llrrrr}
  \toprule
  Dataset & Task & No. of & Binary & NPU  & Total \\
          &      &  layers    & search   & correction & passes \\
  \midrule
  DC Arc Fault     & Classification  & 14 & 3 & 1 & 4 \\
  Washing Machine  & Regression   & 9  & 3 & 3 & 6 \\
  Gen.\ TS Forecast& Forecasting  & 2  & 5 & 0 & 5 \\
  \bottomrule
  \end{tabular}}
  \end{table}

\section{Conclusion}
  \label{sec:conclusion}
  We presented HAMP, a fully automatic, deterministic, Hessian-aware mixed precision QAT pipeline designed for MCU deployment under hardware-constrained bitwidths. HAMP combines per-layer Hessian sensitivity estimation, greedy bitwidth assignment, automatic average bitwidth calibration, and sensitivity-guided NPU compatibility correction. 
  
  The most significant result is the recovery from catastrophic quantization failures. On Washing Machine Load weighing dataset, methods such as PTQ, uniform 8-bit QAT, uniform 4-bit QAT fail while HAMP recovers R$^2 = 0.99$ matching the float32 baseline. On classification tasks, HAMP achieves up to $1.73\times$ inference speedup and $1.72\times$ Flash reduction over uniform 8-bit QAT. On the MLPerf Tiny Visual Wake Words benchmark, it matches uniform 8-bit QAT accuracy at half the average bitwidth. This confirms that sensitivity guided mixed precision is necessary to address the shortcomings of uniform quantization in resource constrained edge AI systems.
  
  HAMP currently only quantizes the weights to mixed precision and keeps the activations at 8-bits. This is because the target NPUs only support 8-bit activations. Further work includes extending HAMP to hardware platforms that support mixed precision activations. We also intend to evaluate HAMP on transformer based architectures for time series tasks. Another task includes incorporating hardware measured latency and SRAM usage directly into the sensitivity metric to obtain better hardware-aware models.

\bibliography{hamp}
\bibliographystyle{mlsys2025}
\hypersetup{pdfsubject={HAMP}}
\end{document}